\documentclass[letterpaper,journal]{IEEEtran}

\ifdefined\pdfminorversion
\fi

\usepackage{amsmath,amsfonts}
\usepackage{algorithmic}
\usepackage{algorithm}
\usepackage{array}
\usepackage[caption=false,font=normalsize,labelfont=sf,textfont=sf]{subfig}
\usepackage{textcomp}
\usepackage{stfloats}
\usepackage{url}
\usepackage{verbatim}
\usepackage{graphicx}
\usepackage{cite}
\usepackage{booktabs}
\usepackage{multirow}
\usepackage{threeparttable}
\usepackage{makecell}
\usepackage{bm}
\usepackage[hidelinks]{hyperref}
\usepackage{orcidlink}

\begin{document}

\title{AtlasFunGraph: Semantic Atlas-Guided Functional 3D Scene Graph Construction}


\author{
    Jun Tian\,\orcidlink{0009-0001-2063-7362}\textsuperscript{1},
    Zhichao Liao\,\orcidlink{0009-0002-2638-1027}\textsuperscript{1},
    Yangqianyun Ou\,\orcidlink{0009-0004-5276-1749}\textsuperscript{1},
    Yuanhong Zhong\,\orcidlink{0000-0001-5689-1146}\textsuperscript{1,*}\\
    {\normalsize
    \textsuperscript{1}School of Microelectronics and 
    Communication Engineering,}
    {\normalsize Chongqing University, Chongqing, China}\\[3pt]
    {\small *Corresponding author: 
    \texttt{zhongyh@cqu.edu.cn}}
}

\maketitle

\begin{abstract}
Functional 3D scene graphs encode objects, functional parts, and their relationships to support scene understanding and interaction. However, existing methods struggle with fine-grained part detection and reliable functional relation inference. We propose AtlasFunGraph, a Semantic Atlas-guided framework for functional 3D scene graph construction. The Semantic Atlas 
progressively updates scene-specific knowledge of object and part categories, part--host ownership links, and local functional relation templates, guiding hierarchical part detection and local relation candidate generation. Hierarchical detection combines global and host-conditioned searches to improve part coverage, while local-to-remote reasoning integrates 
semantic, geometric, and multi-view evidence to establish local functional structures that guide remote relation inference. Experiments on SceneFun3D, FunGraph3D, and FunThor show that 
AtlasFunGraph outperforms the best baseline for each dataset and metric by 17.5, 13.0, and 22.0 percentage points in part node R@3, and by 11.3, 17.8, and 34.8 percentage points in 
overall functional triplet R@5, respectively. Downstream functional question answering further validates its utility for functional reasoning and operation planning. The code is available at 
\url{https://github.com/simpletj/AtlasFunGraph}.
\end{abstract}


\section{Introduction}

\IEEEPARstart{U}{nderstanding} 3D environments from visual observations requires not only identifying objects and their spatial relationships but also understanding how they can be operated and how they interact with each other. Such capabilities are essential for robotic navigation and manipulation \cite{huang2022language,pmlr-v205-ichter23a,pmlr-v229-rana23a,Ye2016WhatCI,werby2024hierarchical}, augmented and virtual reality (AR/VR) \cite{kolve2017ai2,puig2018virtualhome,li2025satori}, and digital twins \cite{jiang2022ditto,weng2024neural,chen2024urdformer}. Conventional 3D scene graphs provide structured representations of scene entities and their spatial and semantic relationships \cite{armeni20193d,rosinol20203d,gu2024conceptgraphs,Koch_2024_CVPR,hou2026spatial}. However, these representations primarily describe object identities and spatial relationships. They offer limited support for understanding how objects can be operated and how they functionally interact. Bridging this gap requires extending 3D scene understanding beyond object recognition and spatial reasoning to fine-grained functional perception and relation reasoning.

Functional 3D scene graphs address this requirement by explicitly modeling objects, functional parts, and their functional relationships \cite{rotondi2025fungraph,zhang2025open}. Recent approaches have explored sequential relation inference using foundation models \cite{zhang2025open}, joint relation inference through factor-graph reasoning \cite{Fu_2026_funfact}, and 2D visual relationship grounding with temporal graph optimization \cite{10.1007/978-3-032-37553-7_9}. Despite these advances, constructing high-quality functional 3D scene graphs from RGB-D image sequences remains limited by two key challenges. First, fine-grained functional parts, such as handles, knobs, and switches, are often small, visually ambiguous, or partially occluded, making their detection difficult without sufficient visual details and host-object context \cite{geng2023gapartnet,10658199}. Missed parts compromise both node completeness and the coverage of functional relations. Second, local and remote functional relations differ fundamentally in their visual observability \cite{zhang2025open}. While local relations can leverage part--host co-observations to establish instance-level associations, remote relations may connect spatially separated entities whose functional dependencies are difficult to infer from visual observations alone.

To address these challenges, we propose AtlasFunGraph, a framework for constructing functional 3D scene graphs from posed RGB-D sequences. AtlasFunGraph improves the detection of fine-grained functional parts and combines multiple sources of evidence to infer functional relations. First, a dynamically updated Semantic Atlas organizes scene-specific object and part categories, part--host ownership links, and local functional relation templates. These semantic priors guide hierarchical part detection through global and host-conditioned searches. Global search detects functional parts independently of host object detection. Host-conditioned search exploits part--host semantic associations and preserves fine-grained visual details through region-level detection. Together, the two searches improve functional part coverage, providing a more complete set of nodes for subsequent relation construction. Second, to improve the reliability of functional relations, we propose an local-to-remote reasoning strategy that explicitly accounts for the different visual observability of local and remote relations. For local relations, the Semantic Atlas provides category-level functional knowledge, while part--host co-observations provide instance-level visual evidence. Through multi-view 3D fusion, this evidence is aggregated across persistent 3D instances and integrated with semantic and geometric cues to establish reliable local functional structures. For remote relations, where direct visual evidence of functional dependencies is often unavailable, the established local functional graph serves as scene-specific structural context for LLM-based reasoning. In this way, AtlasFunGraph improves both the completeness of functional nodes and the accuracy of functional relations, enabling the construction of more comprehensive and reliable functional 3D scene graphs.

The main contributions of this work are summarized as follows:
\begin{itemize}
    \item  A dynamically updated Semantic Atlas provides unified scene-specific semantic guidance for hierarchical part 
    detection and local relation candidate generation, improving the completeness of fine-grained functional 3D nodes.

    \item A local-to-remote reasoning strategy constructs functional relations based on the different levels of visual evidence available for local and remote relations. It integrates semantic, geometric, and multi-view evidence to establish local functional structures that guide remote relation inference.

    \item Extensive experiments on SceneFun3D, FunGraph3D, and FunThor demonstrate that AtlasFunGraph consistently improves functional part detection and functional triplet prediction over existing methods. Downstream functional question answering further validates its utility for functional reasoning and operation planning.
\end{itemize}

The remainder of this paper is organized as follows. Section~\ref{sec:related_work} reviews prior work on functional 3D scene graphs, and Section~\ref{sec:method} presents the AtlasFunGraph framework.
Section~\ref{sec:experiments} reports comparative and ablation results, and Section~\ref{sec:conclusion} summarizes the findings and discusses limitations and future work.

\section{Related Work}
\label{sec:related_work}

\subsection{3D Scene Graph Representations}
Scene graphs were originally introduced to represent objects and their relationships in images~\cite{Johnson_2015_CVPR,lu2016visual,krishna2017visual,xu2017scene,10189863}. They were subsequently extended to 3D environments by grounding scene entities and relations in reconstructed geometry~\cite{gay2018visual,kim20193,Wald_2020_CVPR}. Research on 3D scene graphs has explored hierarchical spatial organization~\cite{ravichandran2022hierarchical,werby2026keysg}, incremental graph construction~\cite{rosinol2021kimera,Hughes2022Hydra,Wu_2021_CVPR}, and open-vocabulary scene understanding~\cite{gu2024conceptgraphs,Koch_2024_CVPR}.Consistent instance association across views is essential for constructing 3D scene graphs from image sequences. Multi-view mask consistency~\cite{nguyen2024open3dis,yan2024maskclustering,11406142} and instance tracking~\cite{bhalgat2024tracking,nguyen2025any3dis} provide complementary approaches to instance association. Temporal context can further support relation prediction~\cite{feng2025history}. In AtlasFunGraph, multi-view association not only establishes persistent object and part instances but also enables the aggregation of frame-level functional relation evidence across views.

\subsection{Functional Part Perception}
Research on 3D part understanding encompasses fine-grained part segmentation, articulation estimation, and actionable part recognition~\cite{mo2019partnet,wang2019shape2motion,10606274}. Subsequent studies have extended part-level perception from individual objects to complex scenes containing multiple objects~\cite{mao2022multiscan,sun2024opdmulti}. Language-guided methods leverage visual and linguistic supervision to reduce reliance on predefined part taxonomies~\cite{liu2023partslip,umam2024partdistill,ma2025find3d,shu2026text}. At the scene level, Search3D, Semantic Gaussians, and OV-SAM3D advance open-vocabulary 3D scene perception
~\cite{takmaz2025search3d,guo2026semantic,Tai2024OpenVocabularyST}. With a more fine-grained focus, PS3 generates 3D part proposals from multi-view 2D masks~\cite{yen2026ps3}. For functional scene graph construction, part perception requires not only identifying functional parts but also associating them with their host instances. AtlasFunGraph introduces scene-specific part--host priors to jointly guide part detection and local relation candidate generation. These priors support complementary global and host-conditioned searches to improve fine-grained functional part coverage.

\subsection{Functional Relation Inference}
Affordance understanding focuses on actionable regions and their associated actions~\cite{deng2021affordance,mo2021where2act}. Functional scene graphs extend this perspective by explicitly modeling functional relationships between scene entities~\cite{rotondi2025fungraph,rotondi2026scene}. Existing studies have explored functional relationships through observed articulation and exploratory interactions~\cite{gu2025artisg,jiang2024roboexp}, kinematic modeling~\cite{buchner2026articulated}, and online functional mapping~\cite{hu2026functional}. OpenFunGraph sequentially infers local and remote functional relations from reconstructed 3D nodes~\cite{zhang2025open}. FunFact adopts factor-graph reasoning to jointly infer functional relations under cardinality and proximity constraints~\cite{Fu_2026_funfact}. HHOpenFunGraph combines 2D visual relationship grounding with temporal graph optimization to recover hierarchical functional relationships~\cite{10.1007/978-3-032-37553-7_9}. AtlasFunGraph adopts different reasoning mechanisms for local and remote functional relations based on their visual observability. Part--host co-observations provide visual evidence for local instance associations, whereas remote functional dependencies are often not directly observable. Accordingly, AtlasFunGraph integrates semantic, geometric, and multi-view visual evidence to establish local functional structures. These structures subsequently serve as scene-specific context for remote relation inference.

\section{Method}
\label{sec:method}

Given a sequence of aligned RGB-D frames with camera intrinsics and poses, our goal is to construct a directed functional 3D scene graph $\mathcal{G}=(\mathcal{V},\mathcal{E})$. The node set $\mathcal{V}$ contains persistent 3D instances of objects and functional parts, while each directed edge $(v_s,r,v_t)\in\mathcal{E}$ represents a functional relation from source node $v_s$ to target node $v_t$ with predicate $r$. Local relations connect parts to their host objects, while remote relations connect functionally related instances across the scene.

\begin{figure*}[!t]
\centering
    \includegraphics[width=\linewidth]{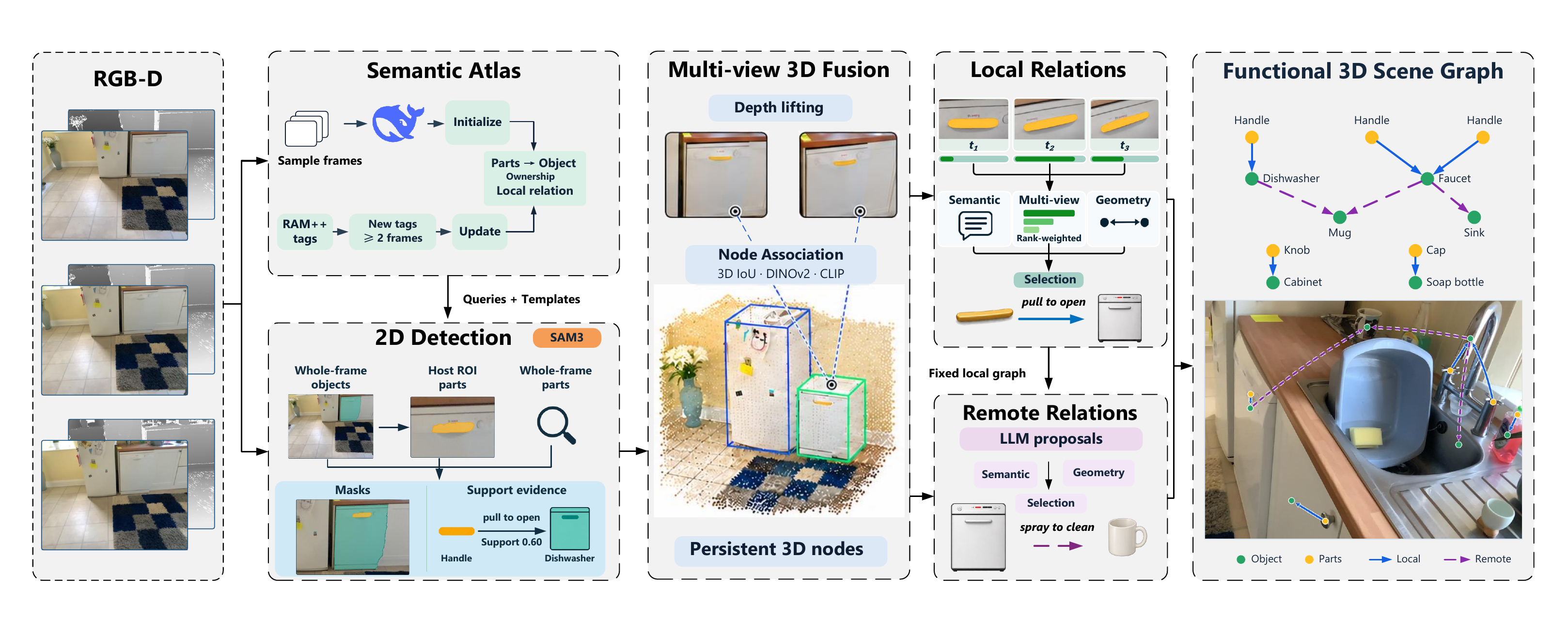}
\caption{Overview of the AtlasFunGraph framework. Given a posed RGB-D sequence, the Semantic Atlas provides scene-specific semantic guidance for object detection, hierarchical part detection, and local relation candidate generation. Multi-view 3D fusion associates observations across frames to construct persistent 3D nodes and aggregate local relation evidence. Local functional relations are then established by integrating semantic plausibility, geometric compatibility, and multi-view support. Finally, the fused 3D nodes and local graph guide LLM-based remote relation inference, with candidate selection based on semantic and geometric compatibility under relation capacity constraints.}
\label{fig:pipeline}
\end{figure*}

As illustrated in Fig.~\ref{fig:pipeline}, the framework consists of four stages. First, the Semantic Atlas provides scene-specific semantic priors for object and part detection and local relation candidate generation (Sec.~\ref{sec:atlas}). Second, 2D detection identifies object and part instances and generates local relation candidates with mask-based spatial support (Sec.~\ref{sec:2d_detction}). Third, multi-view 3D 
fusion associates observations across frames to construct persistent 3D nodes and aggregates local relation evidence across views (Sec.~\ref{sec:fusion}). Finally, a local-to-remote reasoning strategy integrates semantic, geometric, and multi-view evidence to construct 
a local functional graph that provides structural context for remote relation inference (Sec.~\ref{sec:relation}).

\subsection{Semantic Atlas}
\label{sec:atlas}

Individual frames provide only partial scene information, and visual observations alone may be insufficient to determine part--host ownership and functional relations. To address these limitations, a Semantic Atlas is introduced to organize scene-specific semantic priors, including object categories, part categories, ownership links, and local functional relation templates. The atlas provides unified semantic guidance for object detection, functional part detection, and local relation candidate generation.

The atlas focuses on local relations because they can be matched with co-observed parts and objects during 2D detection, while remote relations are inferred later using reconstructed 3D nodes and established local functional structures.

The Semantic Atlas used in frame $t$ is defined as
\begin{equation}
\mathcal{A}^{(t)}
=
\bigl(
\mathcal{C}_{\mathrm{O}}^{(t)},
\mathcal{C}_{\mathrm{P}}^{(t)},
\mathcal{H}^{(t)},
\mathcal{R}_{\mathrm{loc}}^{(t)}
\bigr),
\end{equation}
where $\mathcal{C}_{\mathrm{O}}^{(t)}$ and $\mathcal{C}_{\mathrm{P}}^{(t)}$ denote the sets of object and part categories, respectively. The ownership set $\mathcal{H}^{(t)}$ contains category-level pairs $(p,o)$, where $p$ is a part category and $o$ is its host object category. The local relation set $\mathcal{R}_{\mathrm{loc}}^{(t)}$ contains functional templates $(p,r_{\mathrm{loc}},o)$, where $r_{\mathrm{loc}}$ describes how operating the part affects its host object. For example, a refrigerator handle is associated with a refrigerator through the functional predicate \emph{pull to open}. Object categories may also be included without associated parts.

To construct the initial atlas $\mathcal{A}^{(0)}$, a VLM analyzes $K$ frames uniformly sampled from the input sequence to identify visible object and part categories and determine the scene type. Based on these observations and the scene context, an LLM establishes part--host ownership links and generates local functional relation templates. The LLM also uses common knowledge to supplement potential objects, parts, and local relations not observed in the sampled frames. 
The source of each entry is recorded to distinguish visual observations from LLM-generated hypotheses.

The initial atlas may not cover all categories present in the scene. To improve its coverage, the atlas is dynamically 
updated using frame-level category predictions from RAM++~\cite{huang2025open}. Let $\mathcal{T}_i$ denote the set of retained category labels in frame $i$. The number of distinct frames in which category $c$ has been observed 
up to frame $t$ is defined as
\begin{equation}
n_t(c)
=
\bigl|\{\,i \mid 1 \leq i \leq t,\ 
c \in \mathcal{T}_i\,\}\bigr|.
\end{equation}
A category is eligible for an update if $n_t(c) \geq 2$ and it is not included in the previous atlas after alias matching. When the update interval and budget permit, the LLM generates new atlas entries based on the eligible categories and the existing atlas. Accepted entries are merged into the atlas before detection in frame $t$:
\begin{equation}
\mathcal{A}^{(t)}
=
\mathcal{A}^{(t-1)}
\oplus
\Delta\mathcal{A}^{(t)},
\end{equation}
where $\Delta\mathcal{A}^{(t)}$ contains newly accepted categories, ownership links, and local functional relation templates. The operator $\oplus$ incorporates new entries while preserving existing ones. If no new entries are accepted, the atlas remains unchanged.

The updated atlas provides category queries for object and part detection, ownership priors for host-conditioned part detection, and functional templates for local relation candidate generation.

\subsection{2D Detection}
\label{sec:2d_detction}

The 2D detection stage identifies object and functional part instances in each RGB frame and generates local functional relation candidates. The Semantic Atlas and RAM++ provide complementary semantic guidance for constructing text queries for SAM3~\cite{carion2026sam}, combining scene-specific semantic priors with frame-level category information.

\subsubsection{Object Detection}
For each RGB frame, object queries are selected from the Semantic Atlas and prioritized by RAM++ predictions. SAM3 then performs full-image detection to obtain object instances and their corresponding segmentation masks. These masks provide visual evidence for object localization and define regions of interest (ROIs) for subsequent host-conditioned part detection.

\subsubsection{Hierarchical Part Detection}
\begin{figure}[!t]
    \centering
    \includegraphics[width=\linewidth,trim={9bp 9bp 9bp 9bp},clip]{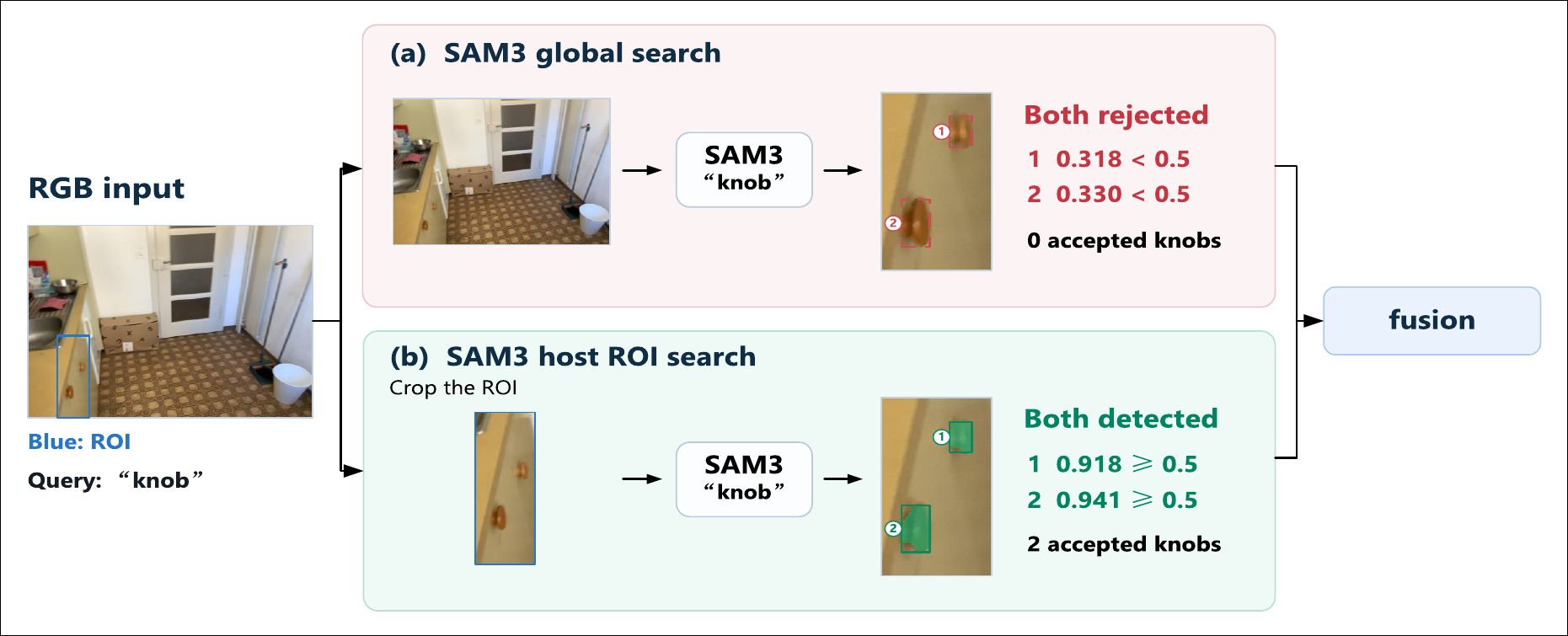}
    \caption{Hierarchical part detection. (a) Global search detects functional parts across the entire image, independently of host object detection. (b) Host-conditioned ROI search exploits part–host semantic priors and preserves fine-grained visual details within cropped host regions. In the illustrated example, two knobs missed by global search are successfully recovered by host ROI search, demonstrating how the two complementary search strategies improve sensitivity to fine-grained functional parts.}
    \label{fig:partsdetection}
\end{figure}

To improve functional part coverage, a hierarchical detection strategy combines global and host-conditioned ROI searches, 
as illustrated in Fig.~\ref{fig:partsdetection}.

Global search uses part queries derived from the Semantic Atlas and RAM++ to detect functional parts across the entire image, allowing parts to be detected even when their host objects are missed. Host-conditioned ROI search uses the ownership links in the Semantic Atlas to select relevant part queries for each detected host object. Searching within ROIs cropped from the original-resolution image preserves fine-grained visual details and increases the likelihood of detecting parts that are difficult to identify in full-image searches. The two search strategies are complementary, improving the coverage of functional parts.

Part detections from both searches are mapped back to the original image coordinates and merged based on mask overlap and detection confidence. Among duplicate detections with the same category and compatible hierarchical context, only the highest-confidence mask is retained. Detections with confidence below $0.5$ are discarded. The resulting object and part observations in frame $t$ are represented as
\begin{equation}
    \mathcal{D}_t
    =
    \{(\ell_i,b_i,M_i,s_i)\}_{i=1}^{N_t},
\end{equation}
where $N_t$ is the total number of retained object and part detections, and $\ell_i$, $b_i$, $M_i$, and $s_i$ denote the category label, bounding box, segmentation mask, and detection confidence, respectively.

\subsubsection{Local Candidates}
Based on the detected instances, local functional relation candidates are generated using the corresponding templates in the Semantic Atlas. While the atlas provides category-level functional knowledge, visual evidence is required to associate a part with its specific host object. Each candidate relation is therefore assigned a spatial support score based on detection confidence and mask overlap. For a part $p$ and an object $o$ in frame $t$, the score is defined as
\begin{equation}
    S_e^{t}(p \to o)
    =
    \min(s_p^t,s_o^t)
    \frac{\lvert M_p^t \cap \widetilde{M}_o^t\rvert}
         {\lvert M_p^t\rvert},
\end{equation}
where $s_p^t$ and $s_o^t$ denote the detection confidences of the part and object, respectively. $M_p^t$ denotes the part mask, and $\widetilde{M}_o^t$ denotes the slightly expanded object mask. The score measures the spatial support for the candidate relation, while the functional predicate is provided by the Semantic Atlas. The local relation evidence is retained for subsequent functional relation construction.

\subsection{Multi-view 3D Fusion}
\label{sec:fusion}

Each 2D detection is lifted into 3D using its instance mask, aligned depth image, camera intrinsics, and camera pose \cite{jatavallabhula2023conceptfusion}. For each lifted observation, 3D geometry is computed, a DINOv2 appearance descriptor is extracted through mask-weighted pooling of patch features from the corresponding image crop \cite{oquab2023dinov2}, and a CLIP text descriptor is obtained by encoding the predicted category label \cite{radford2021learning}. Existing map nodes maintain the accumulated geometry and descriptors of previously accepted observations.

To associate current observations with existing map nodes, an association score is computed by combining geometric overlap, semantic similarity, and appearance similarity. For an observation $i$ and a map node $j$, the score is defined as
\begin{equation}
    S_{ij}
    =
    0.5\,\operatorname{IoU}_{3D}(B_i,B_j)
    + 0.25\,s_{ij}^{\mathrm{sem}}
    + 0.25\,s_{ij}^{\mathrm{app}},
\end{equation}
where $B_i$ and $B_j$ denote the axis-aligned bounding boxes of observation $i$ and map node $j$, respectively.
The semantic similarity $s_{ij}^{\mathrm{sem}}$ and appearance similarity $s_{ij}^{\mathrm{app}}$ are computed as the cosine similarities between the corresponding CLIP text descriptors and DINOv2 appearance descriptors, respectively.

The geometric overlap between the two bounding boxes is quantified by the 3D Intersection over Union 
(IoU)~\cite{ahmadyan2021objectron}, defined as
\begin{equation}
    \operatorname{IoU}_{3D}(B_i,B_j)
    =
    \frac{\operatorname{Vol}(B_i \cap B_j)}
         {\operatorname{Vol}(B_i \cup B_j)},
\end{equation}
where $\operatorname{Vol}(\cdot)$ denotes volume. The IoU is set to zero if the union volume is zero.

A partial one-to-one assignment is obtained using the Hungarian algorithm \cite{https://doi.org/10.1002/nav.3800020109}. Only pairs with positive $\operatorname{IoU}_{3D}$ and an association score of at least $0.45$ are considered eligible for assignment. Unmatched observations satisfying the node-creation criteria initialize new nodes, while unmatched existing nodes remain in the map.

For each matched pair, observation quality and numerical validity are checked before fusion. Accepted point clouds are accumulated and voxel-downsampled, and robust spatial bounds are updated. Appearance descriptors are updated using a normalized exponential moving average, while semantic descriptors and category votes are accumulated with detection-confidence weights. Multi-frame support and geometry quality determine node maturity.

Finally, observation-to-node assignments map 2D local-relation evidence onto persistent 3D node pairs, enabling evidence aggregation across views. The fused node inventory and aggregated evidence support subsequent local-graph construction, followed by remote-relation inference.

\subsection{Functional Relation Construction}
\label{sec:relation}

Functional relations are constructed in a local-to-remote manner to account for their different levels of visual observability. Local relations connect functional parts to their host objects and are established by integrating semantic, geometric, and multi-view evidence from part--host co-observations across frames. Remote relations connect functionally related instances whose dependencies are often not directly observable, with the established local graph providing structural context for their inference.

\subsubsection{Local Relation Construction}
The frame-level local relation candidates generated in Sec.~\ref{sec:2d_detction} are mapped to their corresponding persistent 3D node pairs after multi-view fusion. For each directed instance pair, equivalent predicates are consolidated and their supporting observations across distinct frames are aggregated. A primary functional description is retained for each set of equivalent predicates.

Each candidate edge $e$ is scored by combining semantic plausibility, geometric compatibility, and multi-view support:
\begin{equation}
    S_e^{\mathrm L}
    = 0.25\,s_e^{\mathrm{sem}}
    + 0.25\,G_e^{\mathrm L}
    + 0.50\,s_e^{\mathrm{mv}}.
\end{equation}

The semantic score $s_e^{\mathrm{sem}}\in[0,1]$ represents the LLM-estimated semantic plausibility of the corresponding category-level relation template.

The geometric term measures the spatial proximity between a part and its host object surface. Let $d_e^{\mathrm{surf}}$ denote their directed nearest-neighbor surface distance. The geometric compatibility score is defined as
\begin{equation}
    G_e^{\mathrm L}
    = \frac{1}{1+(d_e^{\mathrm{surf}}/0.08\,\mathrm{m})^2}.
\end{equation}

Multi-view support measures the consistency of a candidate relation across different frames. Let $S_e^{(i)}(p\!\to\!o)$ denote the $i$-th highest spatial support score among the $N_e$ distinct observed frames. The scores are aggregated using normalized exponentially decaying rank weights:
\begin{equation}
    s_e^{\mathrm{mv}}
    =
    \frac{
    \sum_{i=1}^{N_e}
    \exp(1-i)\,S_e^{(i)}(p\!\to\!o)
    }{
    \sum_{i=1}^{N_e}\exp(1-i)
    }.
\end{equation}
This aggregation assigns greater importance to stronger observations while maintaining a normalized support score regardless of the number of observed frames.

Candidates are sorted in descending order of their scores and greedily selected subject to the active part-side capacity constraints. The selected edges form a fixed local functional scene graph, which serves as structural context for the subsequent remote relation construction.

\subsubsection{Remote Relation Construction}
With the local graph fixed, the fused 3D nodes, established local relations, and object--part connections are provided to an LLM for remote relation reasoning. Based on the semantic and structural information, the LLM generates candidate remote relation templates. These templates are instantiated over compatible pairs of persistent 3D nodes, with candidate budgets specified for different relation types. Since the nodes aggregate observations across multiple frames, the two endpoints are not required to be co-observed. Node pairs sharing the same host object and pairs already connected by local relations are excluded.

Each remote candidate edge is scored using semantic plausibility and geometric compatibility:
\begin{equation}
    S_e^{\mathrm R}
    = 0.40\,s_e^{\mathrm{sem}}
    + 0.60\,G_e^{\mathrm R}.
\end{equation}

The remote geometric score measures spatial compatibility based on the Euclidean distance between the endpoint centroids. It is defined as
\begin{equation}
    G_e^{\mathrm R}
    =
    \exp\left(
    -\frac{d_e^{\mathrm{ctr}}}{\ell_{\mathrm R}}
    \right),
\end{equation}
where $d_e^{\mathrm{ctr}}$ denotes the Euclidean distance between the endpoint centroids, and $\ell_{\mathrm R}$ is a scene-dependent distance scale defined as
\begin{equation}
    \ell_{\mathrm R} = \max(D,\,0.25\,\mathrm{m}),
\end{equation}
where $D$ is the diagonal length of the bounding box enclosing all 3D node centroids. The minimum scale of $0.25\,\mathrm{m}$ prevents the distance scale from becoming too small in compact scenes, allowing the geometric score to adapt to different scene sizes.

Remote candidates are sorted in descending order of their scores and greedily selected subject to source and target capacity constraints. Relation types that permit multiple functional connections, such as scene control and resource transfer, accommodate multiple edges within their respective candidate budgets. Finally, the selected remote relations are added to the fixed local graph to form the final functional 3D scene graph.

\section{Experiments}
\label{sec:experiments}

\subsection{Experimental Setup}

\begin{table*}[!t]
    \centering
    \caption{Node Recall (\%) on SceneFun3D, FunGraph3D, and FunThor}
    \label{tab:node_evaluation}
    \setlength{\tabcolsep}{6pt}
    \begin{threeparttable}
        \begin{tabular*}{1\textwidth}{@{\extracolsep{\fill}}ll*{6}{c}@{}}
            \toprule
            \multirow{2}{*}{Dataset} & \multirow{2}{*}{Method}
            & \multicolumn{2}{c}{Object Nodes}
            & \multicolumn{2}{c}{Part Nodes}
            & \multicolumn{2}{c}{Overall Nodes} \\
            \cmidrule(lr){3-4}\cmidrule(lr){5-6}\cmidrule(lr){7-8}
            & & R@3 & R@10 & R@3 & R@10 & R@3 & R@10 \\
            \midrule
            \multirow{3}{*}{SceneFun3D} & OpenFunGraph & 72.3 & 79.5 & 67.3 & 82.9 & 69.1 & 81.7 \\
             & FunFact & 94.6 & $\bm{98.2}$ & 69.8 & 77.6 & 78.6 & 84.9 \\
             & Ours & $\bm{95.5}$ & $\bm{98.2}$ & $\bm{87.3}$ & $\bm{91.2}$ & $\bm{90.2}$ & $\bm{93.7}$ \\
            \midrule
            \multirow{3}{*}{FunGraph3D} & OpenFunGraph & 63.9 & 77.9 & 46.8 & 62.1 & 54.6 & 69.3 \\
             & FunFact & $\bm{93.0}$ & $\bm{95.6}$ & 68.6 & 80.0 & 79.9 & 87.1 \\
             & Ours & 85.4 & 92.4 & $\bm{81.6}$ & $\bm{85.3}$ & $\bm{83.3}$ & $\bm{88.5}$ \\
            \midrule
            \multirow{3}{*}{FunThor} & OpenFunGraph & 18.1 & 21.9 & 29.8 & 42.1 & 21.0 & 26.7 \\
             & FunFact & $\bm{81.7}$ & $\bm{88.4}$ & 70.9 & 78.7 & 79.0 & 85.9 \\
             & Ours & 76.0 & 84.8 & $\bm{92.9}$ & $\bm{95.0}$ & $\bm{82.3}$ & $\bm{87.4}$ \\
            \bottomrule
        \end{tabular*}
    \end{threeparttable}
\end{table*}

\begin{table*}[!t]
    \centering
    \caption{Functional Triplet Recall (\%) on SceneFun3D, FunGraph3D, and FunThor}
    \label{tab:triplet_evaluation}
    \setlength{\tabcolsep}{6pt}
    \begin{threeparttable}
    \begin{tabular*}{1\textwidth}{@{\extracolsep{\fill}}ll*{6}{c}@{}}
        \toprule
        \multirow{2}{*}{Dataset} & \multirow{2}{*}{Method}
        & \multicolumn{2}{c}{Node Association}
        & \multicolumn{2}{c}{Edge Prediction}
        & \multicolumn{2}{c}{Overall Triplets} \\
        \cmidrule(lr){3-4}\cmidrule(lr){5-6}\cmidrule(lr){7-8}
        & & R@5 & R@10 & R@5 & R@10 & R@5 & R@10 \\
        \midrule
        \multirow{3}{*}{SceneFun3D} & OpenFunGraph & 77.4 & 79.5 & 65.6 & 71.6 & 50.8 & 56.9 \\
         & FunFact & 72.8 & 77.4 & 54.2 & 64.9 & 39.5 & 50.3 \\
         & Ours & $\bm{90.2}$ & $\bm{91.8}$ & $\bm{68.8}$ & $\bm{82.7}$ & $\bm{62.1}$ & $\bm{75.9}$ \\
        \midrule
        \multirow{3}{*}{FunGraph3D} & OpenFunGraph & 50.0 & 61.7 & 41.3 & 59.9 & 20.7 & 37.0 \\
         & FunFact & 77.8 & 82.2 & 57.0 & 72.0 & 42.6 & 59.1 \\
         & Ours & $\bm{82.2}$ & $\bm{85.2}$ & $\bm{73.5}$ & $\bm{84.7}$ & $\bm{60.4}$ & $\bm{72.2}$ \\
        \midrule
        \multirow{3}{*}{FunThor} & OpenFunGraph & 32.9 & 38.5 & 43.4 & 61.3 & 14.3 & 23.6 \\
         & FunFact & 69.6 & 78.3 & 66.1 & 72.2 & 46.0 & 56.5 \\
         & Ours & $\bm{90.1}$ & $\bm{92.6}$ & $\bm{89.7}$ & $\bm{93.3}$ & $\bm{80.8}$ & $\bm{86.3}$ \\
        \bottomrule
    \end{tabular*}
    \end{threeparttable}
\end{table*}

\subsubsection{Datasets}
Three datasets are used for evaluation: SceneFun3D \cite{10658199}, FunGraph3D \cite{zhang2025open}, and FunThor \cite{Fu_2026_funfact}.
SceneFun3D provides high-resolution laser scans and fine-grained annotations of parts. However, the original dataset does not include functional relations between objects and parts. Therefore, the 20-scene subset with additional functional relation annotations from \cite{zhang2025open} is used.
FunGraph3D contains 14 real-world scenes with annotations of objects, parts, and their functional relations.
FunThor is a synthetic dataset built using AI2-THOR \cite{kolve2017ai2}. It contains 12 scenes with part-level geometry and dense, rule-based functional relation annotations.
These datasets cover common indoor environments, including kitchens, living rooms, bedrooms, and bathrooms.

\subsubsection{Baselines}
Two existing methods are selected as baselines: OpenFunGraph \cite{zhang2025open}, FunFact \cite{Fu_2026_funfact}.
OpenFunGraph employs VLMs and LLMs for object and part detection, semantic description generation, and local and remote functional relation inference. FunFact adopts factor-graph reasoning for functional relation prediction, combining semantic and geometric priors with cardinality and proximity constraints to jointly infer functional edges and estimate their confidence scores.
For a consistent comparison, all methods are run on a single NVIDIA RTX 4090 GPU with 24 GB of memory. LLM inference across all methods uses the same DeepSeek-V4.1-Flash-1017 API, with the reasoning effort set to \texttt{low}.

\subsubsection{Metrics.}
Following OpenFunGraph \cite{zhang2025open}, Recall@$K$ (R@$K$) is used to evaluate node detection and functional triplet prediction. A ground-truth node is correctly matched if a predicted node has a non-zero 3D IoU with it and its ground-truth category ranks among the top-$K$ candidates based on the cosine similarity of CLIP embeddings \cite{radford2021learning}. Node recall is reported at R@3 and R@10 for object nodes, part nodes, and overall nodes. Functional triplet evaluation includes three metrics: Node Association, Edge Prediction, and Overall Triplets. Node Association measures the proportion of ground-truth triplets with both endpoint nodes correctly matched. Edge Prediction measures the proportion of correctly matched functional predicates among triplets with matched endpoints, using top-$K$ matching based on the cosine similarity of BERT embeddings \cite{devlin2019bert}. Overall Triplets measures the proportion of ground-truth triplets with both endpoints and the functional predicate correctly matched. All three triplet metrics are reported at R@5 and R@10.

\begin{figure*}[!t]
\centering
\includegraphics[width=0.9\linewidth,trim={30bp 10bp 30bp 30bp},clip]{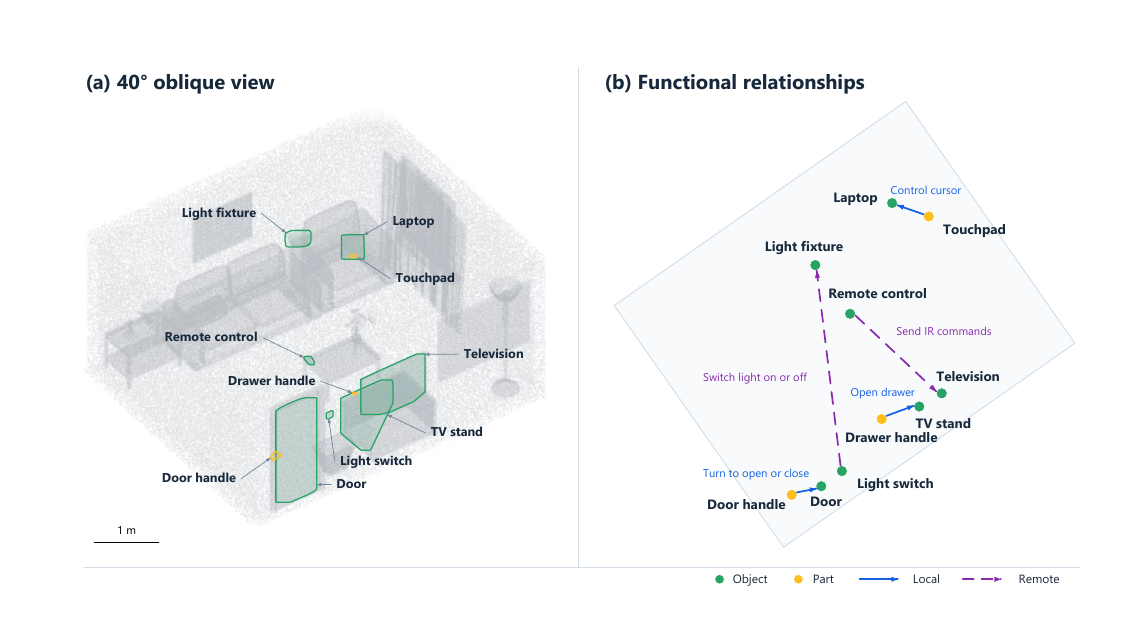}
\caption{Example functional subgraph in a living room.
    (a) A $40^\circ$ oblique view of the scene point cloud, with projected object and part regions outlined in green and yellow, respectively.
    (b) A schematic illustration of the selected nodes, their approximate spatial arrangement, and directed functional relations. Solid blue arrows indicate local relations, while dashed purple arrows indicate remote relations. For clarity, only a subset of the predicted graph, containing 10 nodes and 5 edges, is shown.}
    \label{fig:livingroom-functional-subgraph}
\end{figure*}

\subsection{Results}
\label{sec:results}

\subsubsection{Node Evaluation}
Table~\ref{tab:node_evaluation} reports the node detection results on SceneFun3D, FunGraph3D, and FunThor, with separate evaluations of object nodes, part nodes, and overall nodes. For object detection, AtlasFunGraph achieves the highest R@3 and matches the best R@10 on SceneFun3D. Although its object recall is lower than that of FunFact on FunGraph3D and FunThor, the proposed method maintains competitive performance on both datasets. These results indicate that incorporating fine-grained functional part perception into the scene graph construction process does 
not prevent the framework from maintaining competitive object-level perception across real-world and synthetic indoor environments.

More substantial improvements are observed in functional part detection, where AtlasFunGraph consistently outperforms both baselines at R@3 and R@10 across all three datasets. Compared with the best-performing baseline for each dataset and metric, the proposed method improves part node R@3 by 17.5, 13.0, and 22.0 percentage points on SceneFun3D, FunGraph3D, and FunThor, respectively. The corresponding improvements in R@10 are 8.3, 5.3, and 16.3 percentage points. These gains highlight the effectiveness of the proposed framework in recovering functional parts that are challenging to detect using existing methods. The improved part recall is consistent with the design of the Semantic Atlas and the hierarchical part detection strategy. Specifically, the Semantic Atlas provides scene-specific category information and part--host ownership priors, enabling the detection process to incorporate relevant semantic context beyond individual visual observations. Meanwhile, global search allows functional parts to be detected independently of successful host object detection, whereas host-conditioned ROI search preserves fine-grained visual details that may be lost during whole-image processing. The complementary nature of these two searches provides a mechanism for improving functional part coverage. The consistent improvements across real-world and synthetic datasets indicate that the proposed part detection strategy is effective across the evaluated indoor environments.

For overall node detection, AtlasFunGraph achieves the highest recall at both R@3 and R@10 across all three datasets. Compared with the best-performing baseline, the proposed method improves overall node R@3 by 11.6, 3.4, and 3.3 percentage points, while the corresponding improvements in R@10 are 8.8, 1.4, and 1.5 percentage points, respectively. Despite the relatively lower object recall on FunGraph3D and FunThor compared with FunFact, the substantial improvements in functional part detection compensate for this limitation, resulting in higher overall node recall. This observation is particularly relevant to functional 3D scene graph construction, where scene representation requires not only the identification of objects but also the localization of the functional parts through which these objects can be operated. Missing functional parts directly limits the set of available relation endpoints and consequently restricts the coverage of functional relations that can be constructed. By recovering a larger proportion of fine-grained functional parts while maintaining competitive object detection performance, 
AtlasFunGraph provides a more complete representation of functional scene entities and establishes a stronger node foundation for subsequent instance-level functional relation construction.

\subsubsection{Triplet Evaluation}
Table~\ref{tab:triplet_evaluation} presents the functional triplet evaluation results on the three datasets. AtlasFunGraph consistently outperforms both baselines in node association, edge prediction, and overall triplet recall at both R@5 and R@10 across all datasets. Compared with the best-performing baseline for each dataset and metric, the proposed method improves overall triplet R@5 by 11.3, 17.8, and 34.8 percentage points on SceneFun3D, FunGraph3D, and FunThor, respectively. The corresponding improvements in R@10 are 19.0, 13.1, and 
29.8 percentage points. These consistent gains reflect improvements in both functional entity perception and instance-level functional relation construction.

For node association, AtlasFunGraph achieves R@10 values of 91.8\%, 85.2\%, and 92.6\% on the three datasets, respectively. These results are consistent with the improved node detection performance, particularly in fine-grained functional part detection. Improved part coverage increases the proportion of functional triplets for which both endpoint instances can be correctly matched, providing a more complete node foundation for functional relation construction. For edge prediction, the proposed method improves R@5 over the best-performing baseline by 3.2, 16.5, and 23.6 percentage points, with corresponding improvements of 11.1, 12.7, and 21.1 percentage points in R@10. Since edge prediction is evaluated on triplets with correctly matched endpoints, these gains indicate that the advantages of AtlasFunGraph extend beyond improved node 
coverage to functional predicate prediction. The results support the effectiveness of the proposed local-to-remote reasoning strategy, which integrates semantic, geometric, and multi-view evidence to establish local functional structures and subsequently leverages these structures as scene-specific context for remote relation inference. The substantial improvements in overall triplet recall thus reflect the complementary contributions of enhanced functional entity perception and improved instance-level functional relation prediction.

Although AtlasFunGraph achieves the highest edge prediction recall among all evaluated methods on the three datasets, its performance on SceneFun3D and FunGraph3D remains lower than that on FunThor, limiting the overall triplet recall on the two real-world datasets. One possible contributing factor is the sensitivity of BERT-based top-$K$ matching to variations in predicate wording and semantic granularity. For example, in FunGraph3D, the predicted predicate \emph{rotate to adjust the setting} captures part of the annotated function \emph{rotate to open or close, or to adjust the temperature and setting}. Despite their partial semantic agreement, the triplet is counted as a miss because the annotated predicate falls outside the top ten BERT matches. This example suggests that the adopted evaluation protocol may not fully reflect partially correct functional descriptions when the predicted and annotated predicates differ in semantic granularity. Nevertheless, partial 
semantic agreement does not necessarily imply complete functional equivalence, and further improvements in functional relation prediction remain necessary. Overall, the consistent gains across real-world and synthetic datasets demonstrate the effectiveness of AtlasFunGraph in constructing more complete functional 3D scene graphs with improved instance-level functional relation prediction.

\subsubsection{Qualitative Evaluation}
Fig.~\ref{fig:livingroom-functional-subgraph} illustrates a representative functional subgraph constructed by AtlasFunGraph for a living room scene. The constructed graph captures fine-grained functional parts, such as the touchpad, drawer handle, and door handle, together with their local functional relations to the corresponding host objects. In addition to these part--host functional associations, the graph captures remote functional relations between spatially separated instances, such as a light switch controlling a light fixture and a remote control sending commands to a television. These examples illustrate how AtlasFunGraph represents not only how individual objects can be operated through their functional parts but also how operations on one entity affect other entities in the scene. By integrating local functional structures and remote functional dependencies within a unified 3D scene graph, the proposed framework supports interaction-oriented scene understanding beyond conventional object-level and spatial descriptions.

\subsection{Ablation Studies}
\label{sec:ablation}

\begin{table}[!t]
    \centering
    \caption{Ablation Study of the Semantic Atlas and Part Detection on FunThor (\%)}
    \label{tab:ablation_perception}
    \setlength{\tabcolsep}{2pt}
    \renewcommand{\arraystretch}{1.1}
    \begin{threeparttable}
    \begin{tabular*}{\columnwidth}
        {@{\extracolsep{\fill}}lcccccccc@{}}
        \toprule
        \multirow{2}{*}{Method}
        & \multicolumn{2}{c}{\makecell{Object\\Nodes}}
        & \multicolumn{2}{c}{\makecell{Part\\Nodes}}
        & \multicolumn{2}{c}{\makecell{Overall\\Nodes}}
        & \multicolumn{2}{c}{\makecell{Overall\\Triplets}} \\
        \cmidrule(lr){2-3}
        \cmidrule(lr){4-5}
        \cmidrule(lr){6-7}
        \cmidrule(lr){8-9}
        & R@3 & R@10
        & R@3 & R@10
        & R@3 & R@10
        & R@5 & R@10 \\
        \midrule
        Ours
        & \textbf{76.0} & \textbf{84.8}
        & \textbf{92.9} & \textbf{95.0}
        & \textbf{82.3} & \textbf{87.4}
        & \textbf{80.8} & \textbf{86.3} \\
        Online-only Atlas
        & 62.7 & 81.6
        & 72.1 & 90.1
        & 67.4 & 76.7
        & 65.8 & 68.9 \\
        w/o Global Search
        & \textbf{76.0} & \textbf{84.8}
        & 79.4 & 89.4
        & 76.9 & 86.0
        & 71.4 & 71.5 \\
        w/o ROI Search
        & \textbf{76.0} & \textbf{84.8}
        & 89.4 & 92.3
        & 79.4 & 86.8
        & 78.3 & 83.2 \\
        \bottomrule
    \end{tabular*}
    \end{threeparttable}
\end{table}

\begin{table}[!t]
    \centering
    \caption{Ablation Study of Local-to-Remote Relation Construction on FunThor (\%)}
    \label{tab:ablation_relations}
    \setlength{\tabcolsep}{2pt}
    \renewcommand{\arraystretch}{1.1}
    \begin{threeparttable}
    \begin{tabular*}{\columnwidth}
        {@{\extracolsep{\fill}}l*{6}{c}@{}}
        \toprule
        \multirow{2}{*}{Method}
        & \multicolumn{2}{c}{\makecell{Local\\Triplets}}
        & \multicolumn{2}{c}{\makecell{Remote\\Triplets}}
        & \multicolumn{2}{c}{\makecell{Overall\\Triplets}} \\
        \cmidrule(lr){2-3}
        \cmidrule(lr){4-5}
        \cmidrule(lr){6-7}
        & R@5 & R@10
        & R@5 & R@10
        & R@5 & R@10 \\
        \midrule
        Ours
        & \textbf{89.0} & \textbf{90.1}
        & \textbf{70.0} & \textbf{81.4}
        & \textbf{80.8} & \textbf{86.3} \\
        \makecell[l]{Joint \\ Inference}
        & 79.1 & \textbf{90.1}
        & 62.9 & 71.4
        & 72.1 & 82.0 \\
        \bottomrule
    \end{tabular*}
    \end{threeparttable}
\end{table}

To assess the contributions of the proposed components, we conduct ablation studies on FunThor from two perspectives: scene-specific semantic guidance for functional node construction and local-to-remote reasoning for functional relation construction. Four variants are evaluated: \textbf{(i) Online-only Atlas}, which constructs the Semantic Atlas incrementally from frame-level observations without visual preview, scene-level initialization, or constrained updates; \textbf{(ii) w/o Global Search}, which retains only host-conditioned ROI search for part detection; \textbf{(iii) w/o ROI Search}, which retains only global part search; and \textbf{(iv) Joint Inference}, which jointly infers local and remote functional relations using an LLM based on the reconstructed 3D node categories and geometry. The remaining pipeline settings are kept unchanged.

\subsubsection{Effect of the Semantic Atlas}
As shown in Table~\ref{tab:ablation_perception}, replacing the proposed Semantic Atlas construction strategy with online-only construction reduces object and part node R@3 by 13.3 and 20.8 percentage points, respectively. The degradation is particularly pronounced for functional 
parts, highlighting the importance of scene-specific semantic priors for fine-grained perception. Beyond node detection, overall triplet R@5 and R@10 decrease from 80.8\% to 65.8\% and from 86.3\% to 68.9\%, respectively. These results support the role of the Semantic Atlas as a unified source of semantic guidance for both functional entity detection and local relation candidate generation. Scene-level initialization provides category and part--host priors beyond individual frame observations, while constrained updates progressively extend their coverage as new categories are observed.

\subsubsection{Effect of Hierarchical Part Detection}
Removing global or host-conditioned ROI search reduces part node R@3 by 13.5 and 3.5 percentage points, respectively, while object recall remains unchanged. The corresponding overall triplet R@5 decreases from 80.8\% to 71.4\% and 78.3\%, respectively. The larger degradation without global search indicates the importance of detecting functional parts independently of successful host object detection. Meanwhile, the 
additional improvement obtained with ROI search is consistent with its ability to exploit part--host ownership priors and preserve fine-grained visual details within host regions. These results demonstrate the complementary roles of the two search strategies in improving functional part coverage and highlight the importance of complete relation endpoints for subsequent functional graph construction.

\subsubsection{Effect of Local-to-Remote Reasoning}
Table~\ref{tab:ablation_relations} compares the proposed local-to-remote reasoning strategy with joint inference using identical reconstructed 3D nodes, thereby separating the contribution of relation construction from that of node perception. The proposed strategy 
improves overall triplet R@5 and R@10 by 8.7 and 4.3 percentage points, respectively. Specifically, local triplet R@5 increases from 79.1\% to 89.0\%, while remote triplet R@5 and R@10 improve by 7.1 and 10.0 percentage points, respectively. Local triplet R@10 remains unchanged at 90.1\%. These results support the proposed design of exploiting the distinct visual observability of local and remote functional relations. 
For local relations, integrating semantic and geometric cues with multi-view visual evidence facilitates reliable instance-level part--host associations. For remote relations, where direct visual evidence of functional dependencies is often unavailable, the established local 
graph provides scene-specific structural context for LLM-based reasoning. The improvements in both local and remote triplet recall support the effectiveness of the proposed local-to-remote strategy.

\subsection{Downstream Functional Question Answering}
\label{sec:functional_qa}

Beyond node and triplet recall, it is important to assess the practical utility of the constructed functional scene graphs.
To this end, inspired by OpenFunGraph~\cite{zhang2025open}, a downstream functional question answering task is conducted to evaluate instance selection and operation planning.
A total of 60 questions are constructed from annotated functional relations across FunThor scenes, with 20 questions at each difficulty level:
\textbf{(i) L1 (Single Operation):} identifying an instance to operate to achieve a single goal;
\textbf{(ii) L2 (Two Operations):} identifying two operations that can be performed in either order;
\textbf{(iii) L3 (Staged Plan):} generating a sequence of operations under ordering and waiting constraints.
All questions are expressed in natural language without providing instance coordinates.

For each question, LLM receives the question and a JSON representation of the predicted scene graph. To evaluate the contribution of functional relations, two graph representations are compared: a graph without functional edges and the full functional graph. Both conditions use the same prompt, model settings, node categories, 3D positions, and ownership links. The only difference is that the full graph includes the predicted local and remote functional edges. The model returns a node ID for L1 and a sequence of instance--action pairs for L2 and L3, with waiting conditions represented as separate steps when required. The corresponding 3D coordinates are retrieved from the predicted graph for answer presentation.

For evaluation, each selected node is matched to the ground-truth instance with the highest 3D bounding-box IoU among instances with compatible categories and non-zero overlap. An L1 answer is correct if the selected instance matches one of the annotated operating instances. For L2, both required instance--action pairs must be correctly identified, regardless of their order. For L3, all required operations must be correct and satisfy the annotated ordering, waiting, and instance-reuse constraints. Both L2 and L3 require exactly the annotated number of operations.

Let $\mathcal{V}_q$ denote the set of valid answers to question $q$, and let $\hat{y}_q$ denote the predicted answer after instance matching. The question-level accuracy is defined as
\begin{equation}
    \operatorname{Acc}(\mathcal{Q})
    =
    \frac{1}{|\mathcal{Q}|}
    \sum_{q \in \mathcal{Q}}
    \mathbf{1}\!\left[\hat{y}_q \in \mathcal{V}_q\right],
\end{equation}
where $\mathcal{Q}$ denotes the question set and $\mathbf{1}[\cdot]$ is the indicator function. Accuracy is reported for each difficulty level and across all questions.

\begin{table}[!t]
    \centering
    \caption{Question-Level Accuracy (\%) on the FunThor Dataset}
    \label{tab:funthor_functional_qa}
    \setlength{\tabcolsep}{3pt}
    \renewcommand{\arraystretch}{1.1}
    \begin{threeparttable}
    \begin{tabular*}{\columnwidth}
        {@{\extracolsep{\fill}}lcc@{}}
        \toprule
        Difficulty & w/o Func. Edges & Full Graph \\
        \midrule
        L1 (Single Operation) & 55.0 & \textbf{65.0} \\
        L2 (Two Operations)   & 15.0 & \textbf{45.0} \\
        L3 (Staged Plan)      & 10.0 & \textbf{20.0} \\
        \midrule
        Overall               & 26.7 & \textbf{43.3} \\
        \bottomrule
    \end{tabular*}
    \end{threeparttable}
\end{table}

As shown in Table~\ref{tab:funthor_functional_qa}, incorporating functional relations improves accuracy across all three difficulty levels, increasing the overall accuracy from 26.7\% to 43.3\%. The largest improvement is observed at L2, with a gain of 30.0\%. These results indicate that functional relations provide useful information for identifying operating instances and planning multiple operations. For the question \emph{``How can I turn on both the room light and the television?''}, the answer is presented as follows:  \emph{``You can turn on the room light using the wall switch located at position $[0.126, -4.336, 1.409]\,\mathrm{m}$ and turn on the television using the remote control located at position $[1.270, -2.157, 0.465]\,\mathrm{m}$.''} Both selections match the annotated operating instances. 

Despite these improvements, L3 remains challenging because successful planning requires complete node coverage and correct reasoning over multiple operations. The predicted graph contains matched instances for all required operations in only 11 of the 20 L3 questions, among which four valid plans are generated using the full graph. These results suggest that functional scene graphs support interaction-oriented reasoning, while complex operation planning still requires improvements in both scene graph completeness and multi-step reasoning.

\section{Conclusion}
\label{sec:conclusion}

In this work, we presented AtlasFunGraph, a framework for constructing functional 3D scene graphs from RGB-D sequences. The proposed Semantic Atlas provides scene-specific semantic guidance for hierarchical part detection and local relation candidate generation. An local-to-remote reasoning strategy establishes local functional structures from multi-view observations to guide remote relation inference. Experiments on three datasets demonstrate consistent improvements in part node recall and overall functional triplet recall. Downstream functional question answering further demonstrates the utility of the constructed graphs for interaction-oriented reasoning.

Despite these improvements, several limitations remain. Remote functional relation inference lacks sufficiently informative constraints compared with local relation construction. Moreover, multi-view 3D fusion of objects and functional parts remains challenging. A systematic framework for functional relation representation and evaluation is also lacking, particularly in handling variations in predicate semantics and granularity. Future work will focus on extending functional 3D scene graphs to dynamic environments, enhancing remote functional relation reasoning, and developing more comprehensive functional relation representations and evaluation protocols.

\bibliographystyle{IEEEtran}
\bibliography{ref}

\end{document}